\documentclass[runningheads]{llncs}
\usepackage[T1]{fontenc}
\usepackage{float}
\usepackage{graphicx}
\usepackage[utf8]{inputenc}
\usepackage{booktabs}
\usepackage{amssymb}
\usepackage{tabularx}
\usepackage{comment}
\usepackage{subcaption}
\usepackage[dvipsnames]{xcolor} 
\usepackage{xcolor}
\usepackage{caption}
\usepackage{soul}
\usepackage{amsmath}
\usepackage{algorithm}
\usepackage{algpseudocode}
\usepackage{tikz}
\usetikzlibrary{positioning,arrows.meta,calc,fit,backgrounds,shapes.geometric}
\definecolor{inkc}{HTML}{1F2933}
\definecolor{mutedc}{HTML}{616E7C}
\definecolor{rulec}{HTML}{9AA5B1}
\definecolor{panelc}{HTML}{F5F7FA}
\definecolor{accentc}{HTML}{2F6FB3}  
\definecolor{warmc}{HTML}{C2662D}    
\definecolor{greenc}{HTML}{3F8F5B}   

\tikzset{
  >={Stealth[length=2.2mm,width=1.6mm]},
  every node/.style={font=\small, text=inkc},
  flow/.style={->, draw=mutedc, line width=0.7pt},
  box/.style={draw=rulec, line width=0.6pt, rounded corners=2pt, fill=white,
              align=center, inner sep=4pt},
  stage/.style={box, minimum height=14mm, text width=24mm},
  stepnum/.style={circle, fill=inkc, text=white, font=\scriptsize\bfseries,
                  inner sep=0pt, minimum size=4mm},
  island/.style={draw=rulec, line width=0.6pt, rounded corners=3pt,
                 minimum width=11mm, minimum height=9mm, fill=white},
  target/.style={island, draw=accentc, line width=1.1pt, fill=accentc!8},
  genome/.style={circle, inner sep=0pt, minimum size=1.6mm, fill=mutedc},
  link/.style={draw=rulec, line width=0.6pt},
  group/.style={draw=rulec, dashed, line width=0.5pt, rounded corners=4pt,
                inner sep=6pt},
  grouplabel/.style={font=\scriptsize\scshape, text=mutedc},
  note/.style={font=\scriptsize, text=mutedc, align=center},
}
\usepackage{adjustbox}

\begin{document}
\title{Self-tuning Evolutionary Search in Quantum Circuits for Classification and Continuous Control}
\titlerunning{Self Tuning Evolutionary QC Search}


\author{Devroop Kar\inst{1}, Ryan Vogt\inst{1}, Travis Desell\inst{1}}

\authorrunning{Kar et al.}

\institute{Golisano College of Computing and Information Sciences, \\ Rochester Institute of Technology, Rochester, NY 14623, USA \\
\email{\{dk7405,rhvvcs,tjdvse\}@rit.edu}\\
}

\maketitle              
\begin{abstract}

Evolutionary quantum architecture search can discover compact variational circuits, but its performance depends on how circuits are trained and how crossover and mutation generate new candidates. We extend simplex hyperparameter optimization (SHO) in EXAQC to evolve the settings that govern quantum circuit search alongside the circuits and their training hyperparameters. In island populations, SHO uses settings from donor genomes to propose crossover rates, mutation counts, and selection weights for eight mutation operators. Each proposal governs how the next circuit is generated. Drawing donors from the target island allows different operator settings to be explored in parallel. We evaluate SHO on four UCI classification datasets and five reinforcement learning environments. In classification, after 2,000 genome evaluations, SHO reduces mean final loss by 20\% on Iris and 48\% on Wine relative to fixed island settings.  In reinforcement learning, after 10,000 evaluations, CartPole reaches a return of 500 in every run, and Walker2d achieves a mean weighted return of $1069 \pm 294$ across island topologies. Learning rates change most consistently across tasks, while crossover and mutation settings generally stay near their initial values. The results show which settings change when SHO uses fitness to guide updates and how islands can adapt the rules they use to generate new circuits.

\end{abstract}

\section{Introduction}
\label{sec:introduction}

The performance of variational quantum circuits (VQCs) on classification and reinforcement learning tasks depends on circuit structure and training settings such as the learning rate. Evolutionary quantum architecture search introduces further choices, including how often to apply crossover and which mutation operators to use. These interacting hyperparameters are costly to tune manually, can be task-dependent~\cite{Moussa2023Hyperparameter,Miháliková2025The,Zaman2024Studying,kulshrestha2026importance}, and may need to change as the search progresses~\cite{desell2017developing}. For example, circuits evolved later in a search may benefit from different learning rates.

Neuroevolution has addressed related problems through reinforcement learning based operator adaptation~\cite{Kogan2022Self-adaptation}, simplex hyperparameter optimization (SHO) for co-evolving recurrent networks and their training settings~\cite{kini2023co,desell2017developing}, and SHO combined with island repopulation~\cite{thakur2023efficient}. Evolutionary quantum architecture search has primarily optimized circuit structures~\cite{ding2022evolutionary,li2023eqnas,zhang2023evolutionary}, leaving joint adaptation of training and evolutionary settings comparatively unexplored.

We extend SHO in EXAQC to co-evolve circuit architectures, training hyperparameters, and the operator settings that govern offspring generation. To our knowledge, this is the first use of SHO to adapt crossover and mutation settings during island-based quantum architecture search. SHO typically draws donors from the target island, allowing different islands to explore different settings in parallel. Our contributions are:
\begin{enumerate}
    \item Extending island-based SHO to propose crossover rates, mutation counts, and selection weights for eight mutation operators before generating each offspring.
    \item Comparing joint adaptation with fixed settings, training-only SHO, and mutation-only SHO on four UCI classification datasets.
    \item Characterizing returns, convergence, and evolved settings under joint adaptation across five reinforcement learning environments.
\end{enumerate}
\section{Related Work}
\label{sec:related_work}

\subsection{Quantum Architecture Search}


Hand-designed variational quantum circuits (VQCs) can be difficult to train when barren plateaus make gradients too small to guide optimization~\cite{mcclean2018barren,cerezo2021cost}. Quantum architecture search (QAS) automates the design of these circuits in several ways. Gradient-based methods relax discrete gate choices so they can be optimized with gradients~\cite{zhang2022differentiable,wu2023quantumdarts}. Other approaches rank candidate circuits with a learned performance predictor~\cite{zhang2021neural} or share weights across candidates within a supernet~\cite{du2022quantum}. Reinforcement learning has also been used to place gates, but exploration can be difficult because agents must choose among many combinations of gate types, qubits, and gate parameters, often with little reward feedback until the circuit is complete~\cite{altmann2024challenges}. Adaptive methods such as ADAPT-VQE take an incremental approach, growing the ansatz one operator at a time~\cite{grimsley2019adaptive}. Evolutionary methods have been explored in quantum circuit design~\cite{lukac2003evolutionary,ruican2008genetic,miranda2021synthesis,sunkel2023ga4qco} and now support QAS of parameterized circuits~\cite{ding2022evolutionary,ding2023multi,zhang2022evolutionary,zhang2023evolutionary,li2023eqnas,ma2024continuous,chen2025evolutionary,li2025aqea,rubio2025towards,sunkel2025quantum}. QNEAT~\cite{giovagnoli2023qneat} and EXAQC~\cite{kar2026investigating} carry ideas from neuroevolution~\cite{stanley2002evolving,ororbia2019examm,liu2021survey} over to quantum circuits, evolving the gate structures while gradient descent trains the gate parameters. These approaches generally fix training and variation settings before search, however operator choice affects circuit evolution~\cite{kolle2025evaluating}, which suggests these settings deserve the same attention as the circuit itself.

\subsection{Hyperparameters of Variational Quantum Circuits}

Hybrid quantum models are sensitive to their training settings. Moussa et al.~\cite{Moussa2023Hyperparameter} measured hyperparameter importance for quantum neural networks across many small datasets and found that a few settings, including the learning rate, account for most of the variation in performance. Similar sensitivity has been reported for quantum-specific hyperparameters of hybrid networks~\cite{Zaman2024Studying}, for the initialization of parameterized circuits~\cite{kulshrestha2026importance}, for the classical optimizer~\cite{bonet2023performance}, and for VQCs used as reinforcement-learning policies~\cite{kolle2024study}. Architecture and hyperparameters also interact: in variational eigensolvers, the best settings depend on the circuit chosen~\cite{Miháliková2025The}. Most tuning approaches assume a fixed circuit. Bayesian optimization has been adapted to VQCs with physics-informed kernels~\cite{nicoli2023physics} and to task- and hardware-dependent circuit settings~\cite{benitez2025bayesian}, and surrogate models reduce the number of circuit evaluations needed~\cite{gustafson2025surrogate}. Meta-learning trains the optimizer itself, with reinforcement learning~\cite{khairy2020learning} or evolution strategies~\cite{friedrich2025learning}. Gradient-free metaheuristics can replace gradient training altogether~\cite{chen2022variational,kolle2024optimizing}. However, performing hyperparameter tuning on each candidate architecture using these strategies would significantly increase the cost of evaluating candidates.

\subsection{Co-evolving Hyperparameters in Neuroevolution}

Neuroevolution offers a cheaper alternative: let each candidate also contain its own hyperparameters and evolve them alongside the architecture. Simplex hyperparameter optimization (SHO)~\cite{kini2023co} does this for recurrent networks in EXAMM. Each new network receives hyperparameters by recombining hyperparameters of well-performing networks in its island, and this method matched or beat almost every fixed setting while converging faster. Thakur et al.~\cite{thakur2023efficient} further combined island repopulation with SHO to co-evolve recurrent network architectures and training hyperparameters. Self-adaptation has also been applied to the search itself: Kogan et al.~\cite{Kogan2022Self-adaptation} used reinforcement learning to adapt a neuroevolution algorithm's operator choices during a run. This work adds a novel extension to island-based SHO in EXAQC, which additionally self-adapts its own settings that govern offspring generation during quantum architecture search. After burn-in, a single simplex step proposes both the training hyperparameters and the crossover rates, mutation count, and mutation selection weights used to generate the offspring circuit.

\section{Methodology}
\label{sec:method}

\begin{figure*}[t]
  \centering
  \begin{adjustbox}{max width=\textwidth}
\begin{tikzpicture}[node distance=5mm][!h]
  \node[island]            (i1) at (0,0)      {};
  \node[target]            (i2) at (1.7,0)    {};
  \node[island]            (i3) at (0,-1.45)  {};
  \node[island]            (i4) at (1.7,-1.45){};
  \foreach \a/\b in {i1/i2, i1/i3, i2/i4, i3/i4}
    \draw[link] (\a) -- (\b);
  \foreach \n in {i1,i2,i3,i4} {
    \node[genome] at ($(\n)+(-0.28,0.12)$) {};
    \node[genome] at ($(\n)+(0,0.12)$) {};
    \node[genome] at ($(\n)+(0.28,0.12)$) {};
    \node[genome] at ($(\n)+(-0.14,-0.14)$) {};
    \node[genome] at ($(\n)+(0.14,-0.14)$) {};
  }
  \node[font=\scriptsize\bfseries, text=accentc, anchor=north east, inner sep=1.5pt]
    at (i2.north east) {$i$};
  \node[group, fit=(i1)(i2)(i3)(i4), inner sep=8pt, inner ysep=10pt] (pop) {};
  \node[grouplabel, anchor=south west] at (pop.north west) {Islands};

  \node[stage, right=11mm of pop.east] (s1)
    {\textbf{Target island}\\[2pt]{\scriptsize round-robin choice of $i$}};
  \node[stage, right=of s1, draw=accentc, line width=0.9pt] (s2)
    {\textbf{SHO}\\[2pt]{\scriptsize $\mathbf{h}$ from $N$ donors\\ on island $i$}};
  \node[stage, right=of s2] (s3)
    {\textbf{Build child}\\[2pt]{\scriptsize operator, $k$ and weights\\ from $\mathbf{h}_{\mathrm{op}}$}};
  \node[stage, right=10mm of s3, draw=greenc, line width=0.9pt] (s4)
    {\textbf{Train}\\[2pt]{\scriptsize Adam / PPO with $\mathbf{h}_{\mathrm{train}}$,\\ giving fitness $f$}};

  \foreach \s/\k in {s1/1, s2/2, s3/3, s4/4}
    \node[stepnum] at (\s.north west) {\k};

  \draw[flow] (s1) -- (s2);
  \draw[flow] (s2) -- (s3);
  \draw[flow] (s3) -- (s4);

  \draw[flow, draw=accentc] ($(i2.east)+(0,0.12)$) -- ++(0.55,0) |- ($(s2.north)+(0,0.6)$)
    node[pos=0.78, above, note, text=accentc] {donors: fitness and $\mathbf{h}$} -- (s2.north);
  \draw[flow] (i2.north) -- ++(0,1.2) -| node[pos=0.3, above, note] {parents} (s3.north);

  \draw[flow, draw=greenc] (s4.south) -- ++(0,-1.1) -| node[pos=0.25, below, note, text=greenc]
    {insert $(g, f, \mathbf{h})$ into island $i$;\ every $T$ insertions the $X$ worst islands go extinct}
    (i4.south);

  \begin{scope}[on background layer]
    \node[group, fit=(s1)(s3), inner ysep=8pt] (master) {};
    \node[group, fit=(s4), inner ysep=8pt, draw=greenc!70] (worker) {};
  \end{scope}
  \node[grouplabel, anchor=north west] at (master.south west) {Master};
  \node[grouplabel, anchor=south east, text=greenc] at (worker.north east) {Worker};
\end{tikzpicture}
  \end{adjustbox}
  \caption{One step of EXAQC with simplex hyperparameter optimization. The master picks a target island in round-robin order and draws the child's hyperparameters $\mathbf{h}$ from parents on that island (\S\ref{sec:sho}). The operator settings in $\mathbf{h}$ decide how the child is built from its parents (\S\ref{sec:operators}); the training settings decide how a worker trains it (\S\ref{sec:fitness}). The trained child, with its fitness and its $\mathbf{h}$, can be inserted back into the target island if their fitness improves over the worst genome in the island, where it can become a parent of later children.}
  \label{fig:overview}
\end{figure*}
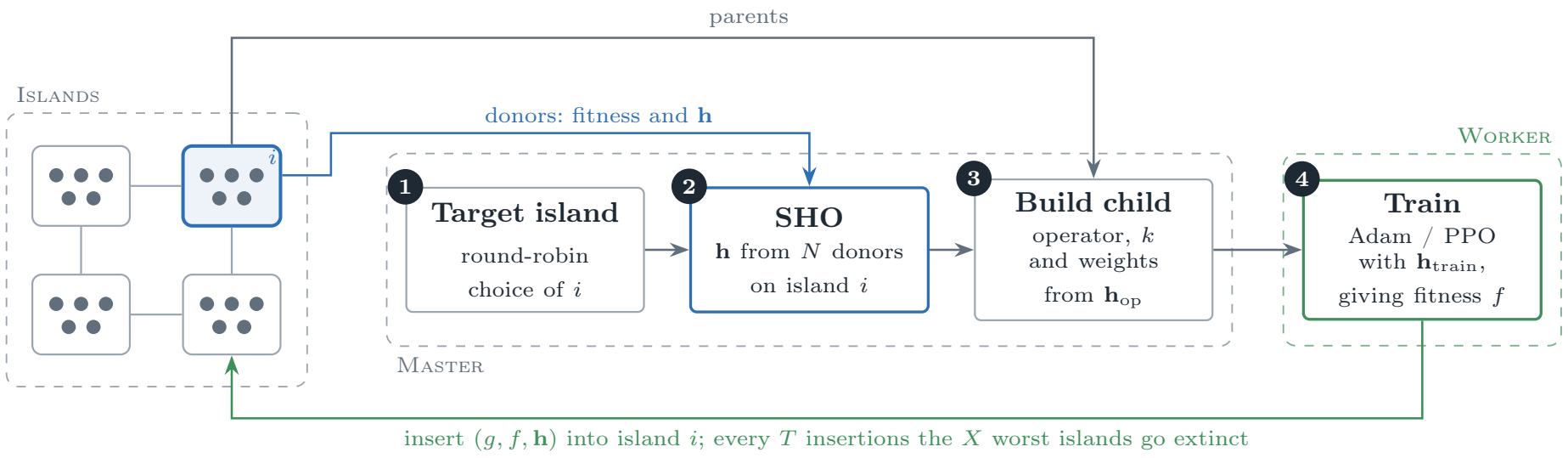

EXAQC evolves hybrid quantum models. For this work, each genome also includes its \emph{training settings}, which optimize its parameters, and the \emph{operator settings} which generated it, which govern offspring construction. Simplex hyperparameter optimization (SHO)~\cite{kini2023co} co-evolves both from parent genomes in the child's target island, which are sampled independently of the parents (Fig.~\ref{fig:overview}).

\subsection{Genome Representation}
\label{sec:genome}

A genome $g = (\mathcal{G}, \boldsymbol{\theta}, E, D, \mathbf{h})$ describes a hybrid model. $\mathcal{G}$ is a list of gates. Each gate has a type (for example $R_Y$, $CRX$ or $CZ$), the qubits it acts on, a real-valued depth that orders it in the circuit, an enabled flag, and a historical innovation number that identifies it across genomes, as in NEAT~\cite{stanley2002evolving}. $\boldsymbol{\theta}$ holds the trainable angles of the parameterized gates. A classical encoder $E$ (a linear layer for tabular and RL inputs, or a small CNN for images) maps the input to rotation angles on the input qubits, and a classical decoder $D$ maps the measured outputs (probabilities or expectation values) to class scores or policy and value outputs. $\mathbf{h}$ is the genome's hyperparameter vector. Lamarckian weight inheritance lets children start from their parents' trained weights, further reduces training cost~\cite{lyu2021experimental}. 


\subsection{Variation Operators}
\label{sec:operators}

A child is produced by one of three crossover operators or by mutation:

\begin{itemize}
  \item \textbf{Binary crossover} combines two parents. A gate present in both parents is always kept; a gate present in only one parent is kept with a fixed probability that favours the fitter parent. Matching gate parameters are recombined by a randomized line search between the two parents' values.
  \item \textbf{$n$-ary crossover} generalizes binary crossover to two or more parents, with the first parent as the primary, and the randomized line search for parameters is done between the primary and average of all other parents.
  \item \textbf{Exponential crossover} picks a random depth and selects the gates before it from the first parent and thewgates from that depth onward from the second.
\end{itemize}

\noindent
Quantum gate parameters as well as encoder and decoder weights of crossover children are recombined with the same simplex line search as SHO (described in Section~\ref{sec:sho}). A mutated child is a copy of one parent to which $k$ mutations are applied, each drawn from the eight operators in Table~\ref{tab:mutations} in proportion to their weights.

\begin{table}[t]
  \centering
  \caption{Mutation operators and their default weights $w$. A mutation is
  selected with probability $w / \sum w$; a selected mutation that cannot change the child is skipped and another one is reselected.}
  \label{tab:mutations}
  \small
  \begin{tabular}{@{}lp{0.62\columnwidth}r@{}}
    \toprule
    Operator & Effect & $w$ \\
    \midrule
    Add gate        & Insert a new gate at a random depth                          & 11 \\
    Reorder gate    & Disable a gate and re-insert a copy at a new depth           & 2 \\
    Qubit swap      & Replace one of a gate's qubits; the result is a new gate     & 2 \\
    Enable gate     & Re-enable a disabled gate                                    & 1 \\
    Disable gate    & Disable an enabled gate                                      & 2 \\
    Clone           & Copy the parent unchanged, so it is trained further          & 2 \\
    Mutate some     & Re-initialize 20\% of the parameters                         & 2 \\
    Mutate all      & Add $\mathcal{N}(0, \pi)$ noise to every parameter           & 2 \\
    \bottomrule
  \end{tabular}
\end{table}

How often each operator is used is set by the operator settings: the three crossover rates $p_{\mathrm{bin}}$, $p_{n\text{-ary}}$, $p_{\exp}$, the mutation count $k$, and the eight mutation weights $w_1,\dots,w_8$. A uniformly generated random number $u \sim \mathcal{U}(0,1)$ selects binary crossover if $u < p_{\mathrm{bin}}$, $n$-ary crossover if $u < p_{\mathrm{bin}} + p_{n\text{-ary}}$, exponential crossover if $u < p_{\mathrm{bin}} + p_{n\text{-ary}} + p_{\exp}$, and mutation otherwise. Table~\ref{tab:tuned} lists the burn-in sampling range and the bounds for SHO proposals for each crossover rate. If the evolved crossover rates sum to more than one, we rescale them to sum to one. SHO adapts crossover rates, mutation count, and mutation weights at the island level using donors from the target island. Each child records the island's operator settings used to generate it in $\mathbf{h}$.


\subsection{Island Model}
\label{sec:islands}

The population is divided into $I$ islands, each a fitness-sorted population of at most $M$ genomes, connected by a fixed topology (for example a ring, a two-dimensional mesh, or fully connected). Children are generated for islands in round-robin order. Until every island has filled for the first time, each child is a mutation of an empty seed circuit. Afterwards, crossover parents come from the target island (intra-island) or, with probability $1 - p_{\mathrm{intra}}$, one parent from the target island and the others from its neighbours (inter-island). Children are always attempt to be inserted into their target island. If a child has the same enabled gates as a genome already there, the more fit of the two is kept, and if the island exceeds $M$ genomes, its worst genome is removed (which could be the new child, i.e., it is discarded). Every $T$ insertions, an extinction event clears the $X$ worst full islands. A cleared island refills with children whose parents come from its best neighbour, and children generated for it before the extinction are discarded unless they are a new global best.

\subsection{Simplex Hyperparameter Optimization}
\label{sec:sho}

Each tuned hyperparameter $h$ has a scale (linear, logarithmic or integer), a small starting range $[a_h, b_h]$ and a wider allowed range $[\ell_h, u_h]$. SHO works in a search space given by
\begin{equation}
  \phi_h(v) =
  \begin{cases}
    \log_{10} v & \text{if $h$ is logarithmic,}\\
    v & \text{otherwise,}
  \end{cases}
  \label{eq:space}
\end{equation}
so the midpoint of $10^{-4}$ and $10^{-2}$ is $10^{-3}$. Mapping back with $\phi_h^{-1}$ clips the value to $[\ell_h, u_h]$ and rounds integer values.

\paragraph{Burn-in.} At the start of the search, each value is drawn uniformly from its starting range in the search space: $h \leftarrow \phi_h^{-1}\bigl(\mathcal{U}(\phi_h(a_h), \phi_h(b_h))\bigr)$.

\paragraph{Simplex step.} After that, SHO picks $N$ random parent genomes, from the child's target island (or from the whole population in a steady-state run). These parents are chosen separately from the parents used to generate the child architecture and weights. Let $h^{\star}$ be the value of the best hyperparameter parent and $\bar{x}_h$ the average of the other $N-1$ in the search space. The child gets
\begin{equation}
  h \leftarrow \phi_h^{-1}\bigl(\bar{x}_h + r\,(\phi_h(h^{\star}) - \bar{x}_h)\bigr), \qquad r \sim \mathcal{U}(-0.5,\, 1.5),
  \label{eq:sho}
\end{equation}
with one $r$ shared by all of the child's hyperparameters. The new value therefore lies on the line between the parents' average towards the best parent, usually between the two but sometimes past either end. If the island has fewer than $N$ genomes, for example right after an extinction, parents are taken from all islands. Since parents normally come from the same island, each island evolves its own settings. Hyperparameters that are not tuned keep their preconfigured values. As shown in Fig.~\ref{fig:overview}, the child's hyperparameters are chosen first. The crossover rates then decide whether the child is made by crossover or mutation, and the mutation count and weights decide how it is mutated. 

\subsection{Tuned Hyperparameters}
\label{sec:tuned}

Table~\ref{tab:tuned} lists the evolved hyperparameters and their ranges. Training hyperparameters are evolved in both steady-state and island populations, and operator settings are evolved in the island configurations. Sampling hyperparameter parents from the target island allows islands to explore different combinations of training and operator settings in parallel. Extinction and repopulation refresh the genome pool available to a repopulating island.

We deliberately do not evolve settings that change what fitness measures, such as the number or seeds of evaluation episodes and the evaluation policy, because genomes scored under different settings would not be comparable. We also hold the training budget (epochs or episodes) fixed: without a cost term, a longer budget almost always improves fitness, and SHO would simply drive it to its upper bound.

\begin{table}[t]
  \centering
  \caption{Evolved hyperparameters. Each has a burn-in range $[a,b]$ and a full
  range $[\ell,u]$; when only one range is given, both are the same.}
  \label{tab:tuned}
  \footnotesize
  \setlength{\tabcolsep}{3.5pt}
  \begin{tabular}{@{}llll@{}}
    \toprule
    Hyperparameter & Scale & $[a,b]$ & $[\ell,u]$ \\
    \midrule
    \multicolumn{4}{@{}l}{\emph{Training settings (all tasks)}} \\
    Learning rate $\eta$        & log    & $[10^{-3}, 5\cdot10^{-2}]$ & $[10^{-5}, 0.3]$ \\
    Adam $\beta_1$              & linear & $[0.9, 0.99]$              & -- \\
    Adam $\beta_2$              & linear & $[0.9, 0.999]$             & -- \\
    Adam $\epsilon$             & log    & $[10^{-9}, 10^{-8}]$       & -- \\
    \addlinespace
    \multicolumn{4}{@{}l}{\emph{Training settings (RL only)}} \\
    Discount $\gamma$           & linear & $[0.97, 0.999]$  & $[0.9, 0.9999]$ \\
    GAE $\lambda$               & linear & $[0.9, 0.98]$    & $[0.8, 0.999]$ \\
    PPO clip                    & linear & $[0.1, 0.3]$ & $[0.05, 0.4]$ \\
    Entropy coefficient         & linear & $[0.005, 0.03]$  & $[0, 0.1]$ \\
    \addlinespace
    \multicolumn{4}{@{}l}{\emph{Operator settings (island model only)}} \\
    Crossover rates (each)      & linear & $[0.05, 0.15]$ & $[0, 1]$ \\
    Mutation count $k$          & integer & $[1, 3]$   & $[1, 10]$ \\
    Add-gate weight             & linear & $[8, 14]$   & $[0, 30]$ \\
    Enable-gate weight          & linear & $[0.5, 1.5]$ & $[0, 10]$ \\
    Other weights (each)        & linear & $[1, 3]$    & $[0, 10]$ \\
    \bottomrule
  \end{tabular}
\end{table}

\subsection{Training and Fitness}
\label{sec:fitness}

Evaluation is asynchronous: a master process generates children and inserts results, while worker processes each train one child at a time, so no worker waits for explicit generations to finish. A worker trains the child with the Adam optimizer using the child's own training settings. For classification, the child is trained by minibatch gradient descent on the cross-entropy loss, and its fitness is the mean of the best training loss and the best validation loss it reached. For reinforcement learning, the child is trained with proximal policy optimization (PPO)~\cite{schulman2017proximal}, and its fitness is the negative of a weighted mean return, $-(\beta\,\bar{R}_{\mathrm{train}} + (1-\beta)\,\bar{R}_{\mathrm{eval}})$ with $\beta = 0.1$, where $\bar{R}_{\mathrm{eval}}$ is the mean return over evaluation episodes with a fixed evaluation seed. In both cases lower fitness is better, and the same fitness ranks genomes within an island and selects the best SHO donor.

\section{Experimental Design}
\label{sec:design}

We investigate whether SHO improves classification fitness and convergence over fixed hyperparameters (RQ1), whether adapting evolutionary operators offers additional benefits (RQ2), and which hyperparameter values emerge across tasks (RQ3). The completed classification experiments compare fixed and adaptive settings within steady-state and island populations. Reinforcement learning (RL) runs characterize SHO without a fixed-setting baseline.

\subsection{Tasks}
\label{sec:tasks}

\paragraph{Classification.} We use four UCI datasets: Iris, Seeds, Wisconsin Breast Cancer, and Wine (Table~\ref{tab:tasks}). Features are angle-encoded directly or through a linear encoder when their dimension exceeds the number of input qubits. A linear or clipped decoder maps output-qubit probabilities to class scores.

\paragraph{Reinforcement learning.} We evaluate Acrobot, CartPole, slippery $4\times4$ FrozenLake (discrete actions), MountainCarContinuous and Walker2d (continuous control). A linear encoder maps observations to quantum inputs; a linear decoder maps output-qubit expectation values to policy and value outputs, using logits for discrete actions or Gaussian policy parameters for continuous actions.

\begin{table}[t]
  \centering
  \caption{Tasks and model sizes (input/output qubits).}
  \label{tab:tasks}
  \footnotesize
  \setlength{\tabcolsep}{3.5pt}
  \begin{tabular}{@{}llcl@{}}
    \toprule
    Task & Kind & Qubits & Encoder / decoder \\
    \midrule
    Iris & 3 classes & 4/2 & identity / linear \\
    Seeds & 3 classes & 7/2 & identity / linear \\
    Breast Cancer & 2 classes & 8/1 & linear / clipped \\
    Wine & 3 classes & 13/2 & identity / linear \\
    \addlinespace
    Acrobot & 3 actions & 4/4 & linear / linear \\
    CartPole & 2 actions & 4/3 & linear / linear \\
    FrozenLake & 4 actions & 4/5 & linear / linear \\
    MountainCarCont. & 1-D control & 2/3 & linear / linear \\
    Walker2d & 6-D control & 6/8 & linear / linear \\
    \bottomrule
  \end{tabular}
\end{table}

\subsection{Configurations and Search Settings}
\label{sec:configs}
\label{sec:search-settings}


The UCI experiments were done with an ablation study of fixed and SHO hyperparameters, under two different population strategies (Table~\ref{tab:configs}). SHO-T evolved only training hyperparameters, SHO-M evolves EXAQC parameters (mutation counts, crossover rates and selection weights), and SHO-TO evolves both training and EXAQC parameters. Steady-state populations of 30 genomes were run with fixed hyperparameters and SHO-T. 6 island populations of 10 genomes were done with fixed hyperparameters, SHO-T, SHO-M, and SHO-TO. 

The fixed configuration uses EXAQC's defaults, including a classification learning rate of $5\cdot10^{-3}$, Adam $(\beta_1,\beta_2,\epsilon)=(0.9,0.999,10^{-8})$, and crossover rates of 0.1 each. Island runs span fully-connected, ring, $2 \times 3$ 2d mesh, tree, star, and random topologies and the results were averaged across the topologies. RL uses SHO-TO on ten islands with the same six topologies.

\begin{table}[t]
  \centering
  \caption{Hyperparameters evolved by each configuration.}
  \label{tab:configs}
  \footnotesize
  \begin{tabular}{@{}lcccc@{}}
    \toprule
    & Fixed & SHO-T & SHO-M & SHO-TO \\
    \midrule
    Training settings (\S\ref{sec:tuned}) & -- & \checkmark & -- & \checkmark \\
    Crossover rates & -- & -- & \checkmark & \checkmark \\
    Mutation count and weights & -- & -- & \checkmark & \checkmark \\
    \midrule
    Steady state & \checkmark & \checkmark & -- & -- \\
    Islands & \checkmark & \checkmark & \checkmark & \checkmark \\
    \bottomrule
  \end{tabular}
\end{table}

Following~\cite{kini2023co}, SHO uses $N=4$ donors, $\ell_1=2$, and $\ell_2=0.5$. Every UCI run evaluates 2{,}000 genomes, with 1--5 mutations per child, 2--5 parents for $n$-ary crossover, and up to 30 training epochs per genome (batch size 3; early stopping after three epochs without improvement). RL runs evaluate 10{,}000 genomes, with 1--7 mutations, 2--7 $n$-ary parents, and PPO training for up to 200 episodes per genome (early stopping after 30 episodes without improvement). The recorded experiments include ten seeds per UCI task and island topology and ten per task for each steady-state group.

\subsection{Evaluation}
\label{sec:evaluation}

\paragraph{Classification.} Genomes are ranked by the mean of their best training and validation cross-entropy losses. The best genome was then used on the testing set with a 80/10/10 split. We report final fitness, mean-class accuracy, and one-vs-rest macro ROC-AUC for the best genome. Best-so-far fitness curves describe convergence. Final-fitness comparisons use two-sided Mann--Whitney $U$ tests, Holm-adjusted over the four tasks, with Vargha--Delaney $\hat{A}_{12}$ effect sizes.

\noindent{\textbf{Reinforcement learning:}} Each genome's fitness is the negative of $0.1\bar R_{\mathrm{train}}+0.9\bar R_{\mathrm{eval}}$, where $\bar R_{\mathrm{eval}}$ is the mean return over ten evaluation episodes; Table~\ref{tab:rl-final} reports the corresponding positive weighted return. We also report training returns and the number of evaluated genomes required to reach 95\% of each run's final improvement ($G_{95}$). 

\noindent{\textbf{Hyperparameter trajectories:}} Each genome logged record burn-in, parent identities, evolved settings, and whether offspring were discarded, inserted, or became island or global bests. We then analyzed within-run diversity, task-specific final settings, and operator outcomes (RQ3).
\section{Results}
\label{sec:results}

\subsection{Runs Analyzed}
\label{sec:runs}

The UCI experiments compare fixed settings and SHO-T in steady-state populations; and fixed settings, SHO-T, SHO-M, and SHO-TO in island populations. Each run evaluated 2,000 genomes. Ten runs (with different seeds) were done for each task, with results recorded for each steady-state group and each of six island topologies (fully connected, ring, $2\times3$ mesh, tree, star, and random). No topology effect was detected within either island group (Kruskal--Wallis, $p\geq0.10$), so island results are pooled. Fitness, accuracy, and ROC-AUC are computed from test data after the search process.



\subsection{Final Quality and Search Speed}
\label{sec:quality}

\begin{table*}[!h]
  \centering
  \caption{Best genome after 2{,}000 evaluated genomes, with fixed hyperparameters and with SHO, in a steady-state population of 30 and on islands. Steady-state + SHO-T and Islands + SHO-T evolve the training settings (learning rate and Adam), Islands + SHO-M evolves the mutation settings (mutation count, crossover rate, operators and weights), and Islands + SHO-TO evolves the training settings together with the crossover rates and mutation settings. Best run and mean $\pm$ standard deviation over runs. $G_{95}$ is the number of genomes a run needs to reach 95\% of its own total improvement (lower is faster); Best is the fastest run. Bold indicates the best value in each column within each dataset}
  \label{tab:uci-final}
  \resizebox{0.95\linewidth}{!}{
  \footnotesize
  \setlength{\tabcolsep}{4pt}
  \begin{tabular}{@{}lrlrlrlrl@{}}
    \toprule
    & \multicolumn{2}{c}{Fitness} & \multicolumn{2}{c}{Accuracy (\%)} & \multicolumn{2}{c}{ROC AUC} & \multicolumn{2}{c}{$G_{95}$} \\
    \cmidrule(lr){2-3}\cmidrule(lr){4-5}\cmidrule(lr){6-7}\cmidrule(l){8-9}
    & Best & Mean $\pm$ std & Best & Mean $\pm$ std & Best & Mean $\pm$ std & Best & Mean $\pm$ std \\
    \midrule
    \multicolumn{9}{@{}l}{\textit{Iris}} \\
    \quad Steady-state & 0.029 & 0.033 $\pm$ 0.004 & 99.2 & 99.0 $\pm$ 0.2 & 0.999 & $\mathbf{0.999 \pm 0.000}$ & 236 & 359 $\pm$ 115 \\
    \quad Steady-state + SHO-T & 0.018 & $\mathbf{0.026 \pm 0.006}$ & \textbf{99.6} & $\mathbf{99.2 \pm 0.2}$ & \textbf{1.000} & 0.998 $\pm$ 0.004 & \textbf{66} & $\mathbf{335 \pm 135}$ \\
    \quad Islands & 0.027 & 0.036 $\pm$ 0.010 & \textbf{99.6} & 98.7 $\pm$ 0.6 & \textbf{1.000} & $\mathbf{0.999 \pm 0.000}$ & 206 & 516 $\pm$ 205 \\
    \quad Islands + SHO-M & 0.026 & 0.038 $\pm$ 0.011 & \textbf{99.6} & 98.6 $\pm$ 0.8 & \textbf{1.000} & $\mathbf{0.999 \pm 0.000}$ & 280 & 537 $\pm$ 156 \\
    \quad Islands + SHO-T & \textbf{0.015} & 0.027 $\pm$ 0.008 & \textbf{99.6} & 99.0 $\pm$ 0.5 & \textbf{1.000} & $\mathbf{0.999 \pm 0.000}$ & 133 & 476 $\pm$ 150 \\
    \quad Islands + SHO-TO & \textbf{0.015} & 0.028 $\pm$ 0.008 & \textbf{99.6} & 99.0 $\pm$ 0.6 & \textbf{1.000} & $\mathbf{0.999 \pm 0.000}$ & 183 & 484 $\pm$ 205 \\
    \addlinespace
    \multicolumn{9}{@{}l}{\textit{Seeds}} \\
    \quad Steady-state & 0.055 & 0.055 $\pm$ 0.027 & 98.5 & $\mathbf{98.5 \pm 1.2}$ & 0.999 & $\mathbf{0.999 \pm 0.002}$ & 1{,}124 & $\mathbf{1374 \pm 243}$ \\
    \quad Steady-state + SHO-T & 0.014 & $\mathbf{0.052 \pm 0.029}$ & \textbf{100.0} & 98.4 $\pm$ 1.0 & \textbf{1.000} & $\mathbf{0.999 \pm 0.001}$ & 1{,}258 & 1568 $\pm$ 231 \\
    \quad Islands & 0.031 & 0.064 $\pm$ 0.019 & 99.4 & 97.9 $\pm$ 1.1 & \textbf{1.000} & $\mathbf{0.999 \pm 0.001}$ & \textbf{775} & 1552 $\pm$ 265 \\
    \quad Islands + SHO-M & 0.014 & 0.060 $\pm$ 0.023 & 99.7 & 97.9 $\pm$ 1.5 & \textbf{1.000} & $\mathbf{0.999 \pm 0.002}$ & 1{,}035 & 1572 $\pm$ 218 \\
    \quad Islands + SHO-T & 0.018 & 0.056 $\pm$ 0.017 & 99.7 & 98.0 $\pm$ 1.1 & \textbf{1.000} & 0.998 $\pm$ 0.003 & 927 & 1470 $\pm$ 277 \\
    \quad Islands + SHO-TO & \textbf{0.009} & 0.058 $\pm$ 0.025 & \textbf{100.0} & 97.9 $\pm$ 1.4 & \textbf{1.000} & $\mathbf{0.999 \pm 0.001}$ & 894 & 1589 $\pm$ 252 \\
    \addlinespace
    \multicolumn{9}{@{}l}{\textit{Wine}} \\
    \quad Steady-state & 0.008 & 0.024 $\pm$ 0.023 & \textbf{100.0} & $\mathbf{100.0 \pm 0.0}$ & 0.998 & 0.997 $\pm$ 0.001 & 702 & $\mathbf{735 \pm 47}$ \\
    \quad Steady-state + SHO-T & \textbf{0.000} & $\mathbf{0.007 \pm 0.010}$ & \textbf{100.0} & 99.9 $\pm$ 0.2 & \textbf{1.000} & $\mathbf{0.999 \pm 0.001}$ & 535 & 916 $\pm$ 258 \\
    \quad Islands & 0.001 & 0.030 $\pm$ 0.019 & \textbf{100.0} & 99.2 $\pm$ 0.9 & \textbf{1.000} & 0.998 $\pm$ 0.002 & 557 & 1125 $\pm$ 292 \\
    \quad Islands + SHO-M & \textbf{0.000} & 0.036 $\pm$ 0.021 & \textbf{100.0} & 99.0 $\pm$ 1.2 & \textbf{1.000} & 0.993 $\pm$ 0.006 & \textbf{442} & 1139 $\pm$ 290 \\
    \quad Islands + SHO-T & \textbf{0.000} & 0.012 $\pm$ 0.010 & \textbf{100.0} & 99.8 $\pm$ 0.3 & \textbf{1.000} & 0.994 $\pm$ 0.012 & 449 & 1037 $\pm$ 284 \\
    \quad Islands + SHO-TO & \textbf{0.000} & 0.016 $\pm$ 0.015 & \textbf{100.0} & 99.7 $\pm$ 0.5 & \textbf{1.000} & 0.998 $\pm$ 0.002 & 529 & 1160 $\pm$ 241 \\
    \addlinespace
    \multicolumn{9}{@{}l}{\textit{Breast Cancer}} \\
    \quad Steady-state & 0.345 & $\mathbf{0.347 \pm 0.002}$ & 98.7 & 98.4 $\pm$ 0.3 & \textbf{0.999} & $\mathbf{0.998 \pm 0.001}$ & 253 & $\mathbf{473 \pm 318}$ \\
    \quad Steady-state + SHO-T & 0.342 & $\mathbf{0.347 \pm 0.003}$ & 99.2 & 98.6 $\pm$ 0.4 & \textbf{0.999} & 0.997 $\pm$ 0.001 & 225 & 614 $\pm$ 395 \\
    \quad Islands & \textbf{0.341} & $\mathbf{0.347 \pm 0.002}$ & 99.3 & $\mathbf{98.7 \pm 0.4}$ & \textbf{0.999} & $\mathbf{0.998 \pm 0.001}$ & 204 & 973 $\pm$ 478 \\
    \quad Islands + SHO-M & \textbf{0.341} & 0.348 $\pm$ 0.004 & 99.3 & 98.6 $\pm$ 0.4 & \textbf{0.999} & 0.996 $\pm$ 0.003 & \textbf{132} & 1068 $\pm$ 434 \\
    \quad Islands + SHO-T & 0.343 & 0.348 $\pm$ 0.002 & \textbf{99.4} & 98.5 $\pm$ 0.5 & \textbf{0.999} & 0.995 $\pm$ 0.004 & 215 & 819 $\pm$ 432 \\
    \quad Islands + SHO-TO & 0.342 & 0.349 $\pm$ 0.004 & 99.3 & 98.5 $\pm$ 0.5 & \textbf{0.999} & 0.997 $\pm$ 0.003 & 155 & 824 $\pm$ 442 \\
    \bottomrule
  \end{tabular}
  }
\end{table*}


\begin{table}[t]
  \centering
  \caption{Pairwise comparisons at 2{,}000 genomes. Each cell is $\hat{A}_{12}$, the probability that a run of the first group ends with lower fitness than a run of the second; $0.5$ means no difference. $^{*}$: two-sided Mann--Whitney $U$, $p<0.05$ after Holm correction over the four tasks. SHO-T on the training settings; SHO-M on the mutation settings; Islands + SHO-TO both.}
  \label{tab:uci-tests}
  \footnotesize
  \setlength{\tabcolsep}{3pt}
  \begin{tabular}{@{}lcccc@{}}
    \toprule
    & Iris & Seeds & Wine & B.\ Cancer \\
    \midrule
    Islands + SHO-T vs Islands & 0.79$^{*}$ & 0.60 & 0.80$^{*}$ & 0.42 \\
    Islands + SHO-M vs Islands & 0.43 & 0.55 & 0.40 & 0.44 \\
    Islands + SHO-TO vs Islands & 0.75$^{*}$ & 0.58 & 0.73$^{*}$ & 0.40 \\
    \addlinespace
    Islands + SHO-T vs Islands + SHO-M & 0.81$^{*}$ & 0.54 & 0.84$^{*}$ & 0.47 \\
    Islands + SHO-T vs Islands + SHO-TO & 0.53 & 0.50 & 0.59 & 0.53 \\
    \addlinespace
    SS + SHO-TO vs Islands & 0.81$^{*}$ & 0.62 & 0.87$^{*}$ & 0.56 \\
    SS + SHO-TO vs Islands + SHO-T & 0.52 & 0.57 & 0.71 & 0.67 \\
    SS + SHO-TO vs Islands + SHO-TO & 0.59 & 0.55 & 0.76 & 0.64 \\
    \bottomrule
  \end{tabular}
\end{table}

\begin{figure*}[!ht]
  \centering
  \includegraphics[width=\textwidth]{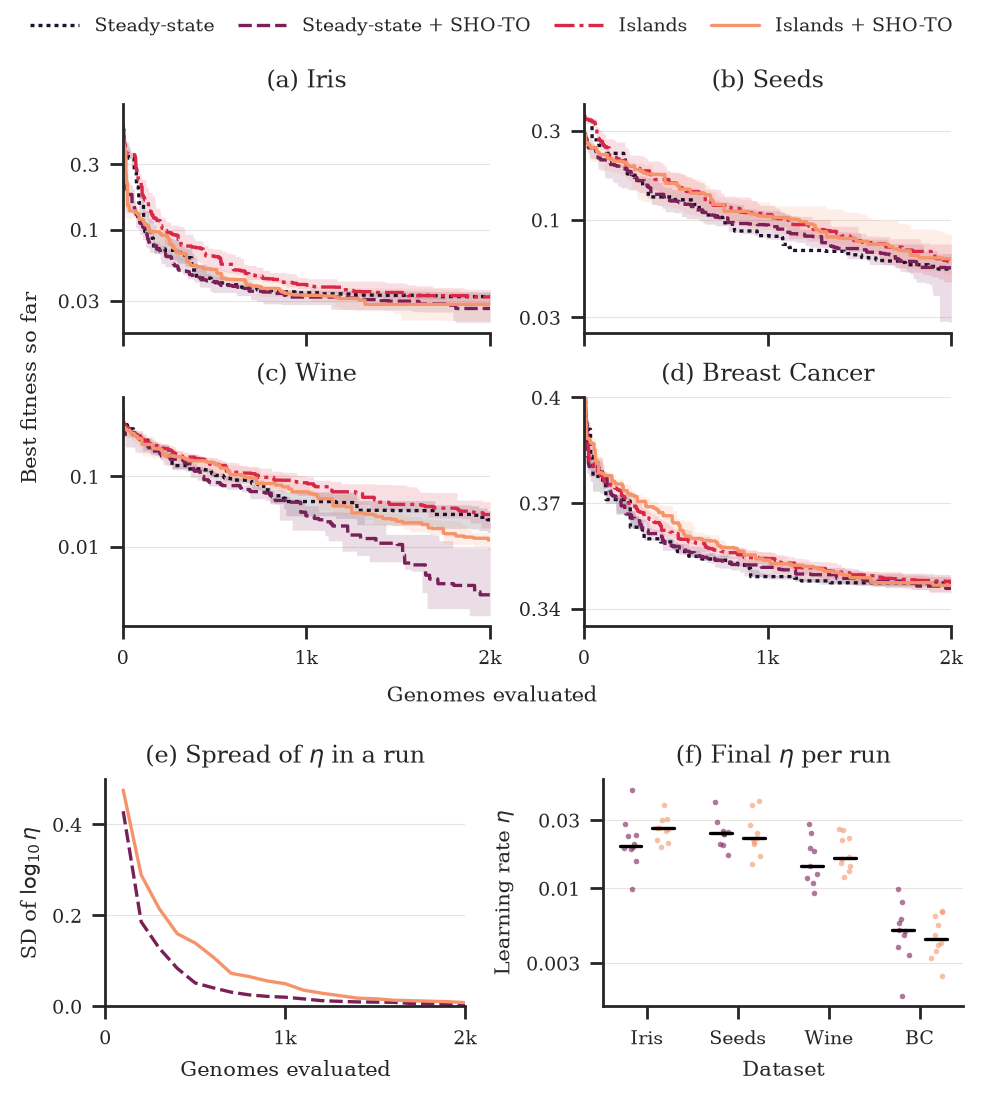}
  \caption{(a)-(d)Best fitness found so far against genomes evaluated, for the four groups of Table~\ref{tab:uci-final}: mean over runs and standard deviation range. (e) Spread of the learning rate $\eta$ during a run: standard deviation of $\log_{10}\eta$ per block of 100 genomes, median over runs; lower means SHO has settled. (f) Final learning rate of each run (median over its last 200 genomes); bars are medians, the dotted line is the top of the burn-in range.}
  \label{fig:uci-convergence}
\end{figure*}
\paragraph{Fitness and convergence.} On Iris and Wine, both SHO-T and SHO-TO improved final fitness relative to fixed island settings. The direct comparison between SHO-T and SHO-TO showed no statistically significant difference on any of the four datasets. Islands + SHO-T lowered mean final fitness relative to fixed islands on Iris (0.027 vs. 0.036; $p_{\mathrm{Holm}}=0.001$) and Wine (0.012 vs. 0.030; $p_{\mathrm{Holm}}=0.001$), and Islands + SHO-TO, which also tunes the crossover rates and mutation settings, gave a similar improvement (Iris 0.028, $p_{\mathrm{Holm}}=0.001$; Wine 0.016, $p_{\mathrm{Holm}}=0.002$). Neither differed significantly from fixed islands on Seeds or Breast Cancer ($p_{\mathrm{Holm}}\geq0.28$; Tables~\ref{tab:uci-final}--\ref{tab:uci-tests}). Tuning the mutation settings alone did not help: Islands + SHO-M ended no better than fixed islands on any task ($\hat{A}_{12}=0.40$--$0.55$, $p_{\mathrm{Holm}}\geq0.93$) and was worse than Islands + SHO-T on Iris and Wine. Adding the operator settings to the training settings gave no further gain ($\hat{A}_{12}=0.50$--$0.59$ between Islands + SHO-T and Islands + SHO-TO, not significant). On Wine, the convergence curves of Islands + SHO-TO and fixed islands diverged mainly in the second half of search (Fig.~\ref{fig:uci-convergence}). Steady-state + SHO-TO had the lowest mean fitness on Iris (0.026), Seeds (0.052) and Wine (0.007), and tied with fixed steady-state on Breast Cancer (0.347). It outperformed fixed islands significantly on Iris and Wine, but its advantage over Islands + SHO-T and Islands + SHO-TO was not substantial. 

\paragraph{Accuracy, circuits, and selection.} Mean accuracy was at least 97.9\% for every configuration, with a maximum between-group difference of 1.3 percentage points (Seeds); ROC-AUC ranged from 0.997 to 0.999. The median number of enabled gates in the best circuits was 21 for Islands + SHO-TO, 26 for Islands and Steady-state, and 28.5 for Steady-state + SHO-TO. Island populations discarded 53\% of offspring, compared with 72--73\% for steady-state populations -- which partially could be because of island repopulation preventing stagnation but also allowing for more genomes to be added while refilling an island.

\subsection{Evolved Hyperparameters}
\label{sec:evolved}


\paragraph{Learning rate and diversity.} Learning rates ($\eta$) changed consistently (Fig.~\ref{fig:uci-convergence}): by genome 2{,}000 they reached $1.9$--$2.5\cdot10^{-2}$ on Iris and Seeds and $1.4$--$1.8\cdot10^{-2}$ on Wine, versus $5.7\cdot10^{-3}$ on Breast Cancer and the fixed default of $5\cdot10^{-3}$. The independently run SHO configurations converged to similar task-specific ranges, with the largest increases on tasks benefiting from SHO. Diversity nevertheless collapsed: the within-run standard deviation of $\log_{10}\eta$ in steady-state SHO declined from 0.43 in the first 100 genomes to 0.02 by genome 1{,}000 and 0.004 by genome 2{,}000; islands retained more variation (0.06 and 0.01 at the latter two points). Final rates still differed between runs, consistent with dependence on early successful genomes.

\paragraph{Other training and operator settings.} Adam $\beta_1$ and $\beta_2$ settled near 0.94--0.95 in both SHO configurations; notably, fixed $\beta_2=0.999$ is outside the evolved initialization range. In Islands + SHO-TO, median crossover rates remained 0.10 each, median mutation count remained 2, and the \texttt{add\_gate} share of total mutation weight was 0.45--0.46 (default 0.46), with other shares within 0.005 of their defaults. Although individual runs converged to different values, no association between final settings and fitness survived Holm correction across tests (minimum uncorrected $p=0.006$; inconsistent correlation signs). The lack of operator adaptation does not imply equivalent operator outcomes. The proportion of offspring becoming a new global best was higher for $n$-ary crossover than for mutation in Islands + SHO (2.0\% vs. 1.4\%), Islands (2.4\% vs. 1.5\%), Steady-state + SHO (1.9\% vs. 1.5\%), and Steady-state (3.1\% vs. 1.5\%), yet the evolved $n$-ary crossover rate remained near 0.10.

\paragraph{Hyperparameter Convergence.}
Plots in Appendix~\ref{app:sho-convergence} show the mean hyperparameter values across island runs, with shaded bands indicating one standard deviation. The learning rate showed the clearest change. It rose early on Iris, Seeds, and Wine and leveled off between $0.017$ and $0.023$, while it fell to about $0.0053$ on Breast Cancer. Most of this separation appeared within the first quarter of the evaluation budget. Adam settings changed less consistently, and mutation selection probabilities generally stayed near their defaults.

\subsection{Reinforcement Learning}
\label{sec:rl}

All five reinforcement learning tasks used SHO-TO (training, mutation and crossover rates) for six island topologies. These runs characterize learned settings and achieved returns; budgets and evaluation protocols appear in Section~\ref{sec:design}.

\begin{table*}[t]
  \centering
  \caption{RL results after 10{,}000 genomes: best run and mean $\pm$ standard deviation over runs, all topologies pooled. Fitness is the weighted return EXAQC maximizes; $R_{\mathrm{train}}$ is the best mean training return of the same genome. MC Cont.: MountainCarContinuous. $G_{95}$: genomes needed to reach 95\% of the run's final improvement, and Gates: average enabled gates in the best circuit.}
  \label{tab:rl-final}
  \footnotesize
  \begin{tabular}{@{}lrlrlrr@{}}
    \toprule
    & \multicolumn{2}{c}{Reward} & \multicolumn{2}{c}{$R_{\mathrm{train}}$} & & \\
    \cmidrule(lr){2-3}\cmidrule(lr){4-5}
    & Best & Mean $\pm$ std & Best & Mean $\pm$ std & $G_{95}$ & Gates \\
    \midrule
    \multicolumn{7}{@{}l}{\textit{SHO-TO}} \\
    \quad Acrobot & -70.2 & -73.3 $\pm$ 1.3 & -83.6 & -88.8 $\pm$ 3.4 & 1{,}035 & 7 \\
    \quad CartPole & 500 & 500 $\pm$ 0 & 500 & 500 $\pm$ 0 & 454 & 2 \\
    \quad FrozenLake & 0.975 & 0.974 $\pm$ 0.001 & 0.752 & 0.737 $\pm$ 0.008 & 1{,}063 & 6.5 \\
    \quad MC Cont. & 99.0 & 95.1 $\pm$ 9.0 & 98.0 & 87.0 $\pm$ 11.7 & 5{,}465 & 12.5 \\
    \quad Walker2d & 1237 & 1069 $\pm$ 294 & 1157 & 1016 $\pm$ 140 & 8{,}125 & 16.5 \\

    \addlinespace
    
    \multicolumn{7}{@{}l}{\textit{Fixed}} \\
    \quad Acrobot & -72.1 & -126.1 $\pm$ 20.8 & -96.0 & -107.2 $\pm$ 7.3 & 2{,}648 & 15 \\
    \quad CartPole & 500 & 500 $\pm$ 0 & 500 & 500 $\pm$ 0 & 793 & 3 \\
    \quad FrozenLake & 0.961 & 0.873 $\pm$ 0.02 & 0.747 & 0.732 $\pm$ 0.011 & 1{,}349 & 12 \\
    \quad MC Cont. & 98.8 & 39.4 $\pm$ 27.6 & 98.3 & 36.0 $\pm$ 26.9 & 56 & 14 \\
    \quad Walker2d & 1122 & 944 $\pm$ 200 & 1002 & 846 $\pm$ 114 & 8{,}068 & 20 \\
    \bottomrule
  \end{tabular}
\end{table*}

\paragraph{Returns and topology.} After 10{,}000 genomes, SHO-TO achieved a higher mean reward than fixed settings on four of the five tasks (Table~\ref{tab:rl-final}). The mean rose from 944 to 1{,}169 on Walker2d, from 39.4 to 95.1 on MountainCarContinuous, from $-126.1$ to $-73.3$ on Acrobot, and from 0.873 to 0.974 on FrozenLake. Every CartPole run reached 500 with either setting. On MountainCarContinuous, the best runs scored about 99 with both settings. With SHO-TO, the average was higher and scores varied less across runs. The best circuits used fewer enabled gates on average with SHO-TO on all five tasks. Acrobot, CartPole, and FrozenLake reached 95\% of their final improvement sooner with SHO-TO. Walker2d reached that point at about 8{,}100 genomes with either setting. On MountainCarContinuous, runs with fixed settings reached most of their smaller gains early, while runs with SHO-TO kept improving for longer.


\paragraph{Evolved hyperparameters.} Learning rate increased relative to its burn-in centre by about $2\times$ on Walker2d (final $6.2\cdot10^{-4}$) and $1.5$--$1.7\times$ on CartPole and FrozenLake, but stayed near its initial value on Acrobot and MountainCarContinuous. Walker2d's entropy coefficient fell from 0.0175 to 0.0085; higher learning rates and lower entropy correlated with higher returns ($\rho=0.70$ and $-0.79$, respectively). MountainCarContinuous instead favoured higher entropy ($\rho=0.83$), consistent with its exploration demands. Discount, GAE $\lambda$, and PPO clip remained near 0.98, 0.94, and 0.21; crossover rates, mutation count, and mutation weights likewise stayed near their initial values (about 0.10, 2, and \texttt{add\_gate} share 0.45--0.48 vs. 0.46). Within-run $\operatorname{SD}(\log_{10}\eta)$ fell from 0.46 early in search to 0.07 late. Unlike classification, mutation generated new global bests slightly more often than $n$-ary crossover (0.30\% vs. 0.23\%).

\paragraph{Hyperparameter Convergence.}
The final mean learning rates differed by environment, ending near $10^{-2}$ on Acrobot, CartPole, and FrozenLake and below $10^{-3}$ on MountainCarContinuous and Walker2d. Two PPO settings also shifted early in the search: Walker2d's entropy coefficient fell from about $0.017$ to $0.009$, and CartPole's discount factor fell from $0.985$ to $0.978$. For most crossover and mutation settings, changes in the mean were small relative to the variation across runs.

\section{Conclusion}
\label{sec:conclusion}

We extended island-based SHO in EXAQC to evolve the crossover rates, mutation counts, and mutation selection weights used to generate new circuits, alongside circuit architectures and their training hyperparameters. On four UCI classification tasks, joint adaptation significantly improved final fitness on Iris and Wine relative to fixed island settings. Its performance was statistically indistinguishable from training-only SHO. Learning rates showed the clearest task-specific changes, while operator settings generally stayed near their initial values. In five reinforcement learning environments, we characterized returns and convergence under joint adaptation. CartPole reached a return of 500 in every run, and Walker2d achieved a mean weighted return of $1169 \pm 294$. Future work will evaluate operator settings using the outcomes of the offspring they produce, test against fixed-setting RL baselines, and assess generalization on held-out data.

\section*{Acknowledgments}
This research used CPU resources provided by Research Computing at Rochester Institute of Technology, and we thank the team for their support~\cite{rit-rc-services}.

\subsubsection*{Statement of contributions.} A.B. designed the underlying algorithm. C.D. adopted the algorithm for the problem, ran the experiments, analysed the results and wrote the first draft. A.B and E.F. supervised the work and revised the paper. All authors approved the final version and take full responsibility for its content.

\subsubsection*{Use of AI tools.} ChatGPT (OpenAI) was used to improve the language of Sections 1, 3 and 4. All AI-generated text and code were checked and edited by the authors. No AI tool was used to generate results, or produce references.

%
%

\bibliographystyle{splncs04}
\bibliography{refs,references_merged,refs_ppsn}

\clearpage
\appendix
\section{Appendix}
\label{sec:app}

\subsection{Hyperparameter Trajectories under SHO}
\label{app:sho-convergence}

\begin{figure}[!h]
    \centering
    \includegraphics[scale=0.8]{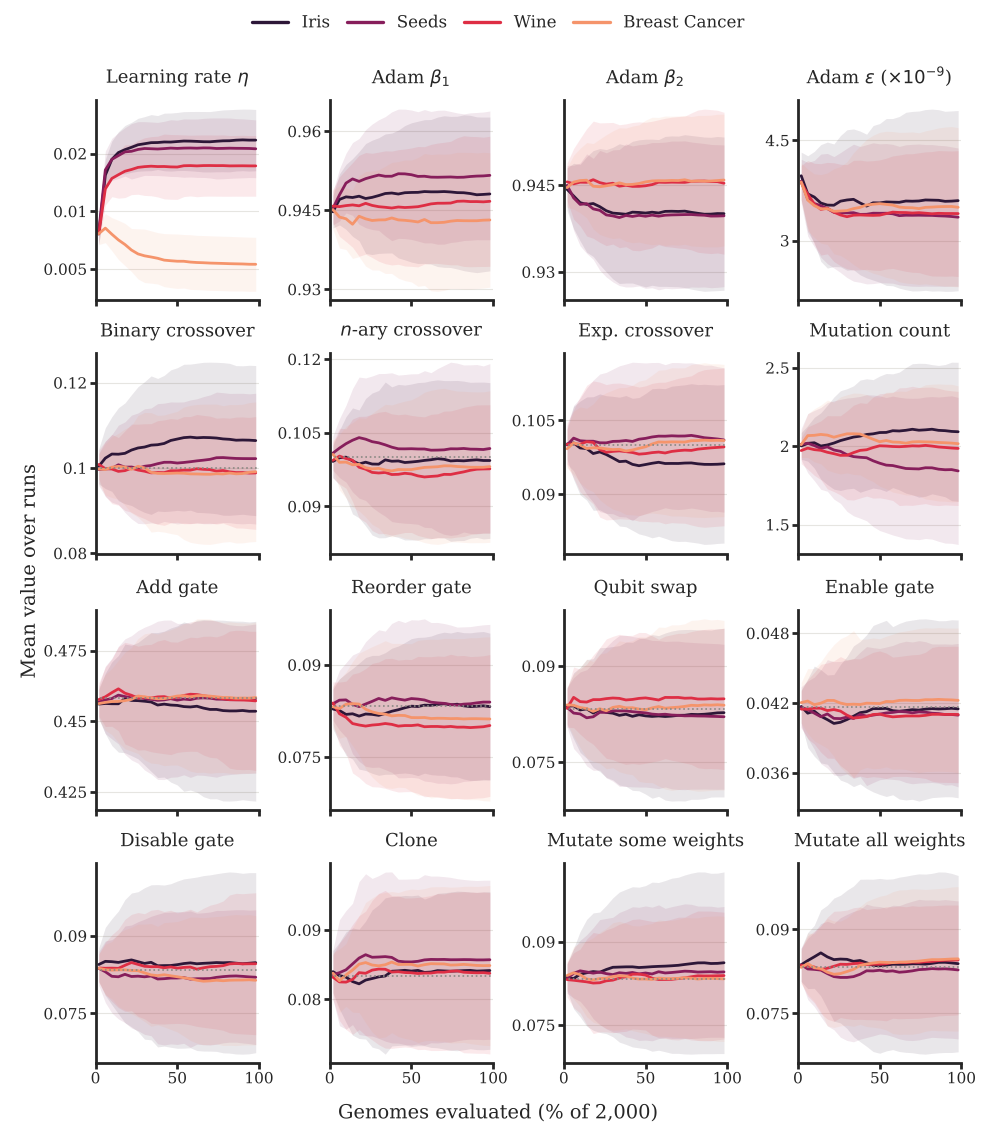}
    \caption{Evolution of the SHO-tuned settings on the UCI tasks (Islands + SHO, 49--50 runs per task). Lines show the mean value over runs as the 2,000-genome budget is used; bands show $\pm$ one standard deviation. Mutation panels show each mutation's probability of being chosen; the dotted line is EXAQC's default. Only the learning rate moves clearly.}
    \label{fig:sho-convergence-uci}
\end{figure}

\begin{figure}[!hb]
    \centering
    \includegraphics[width=1.0\linewidth]{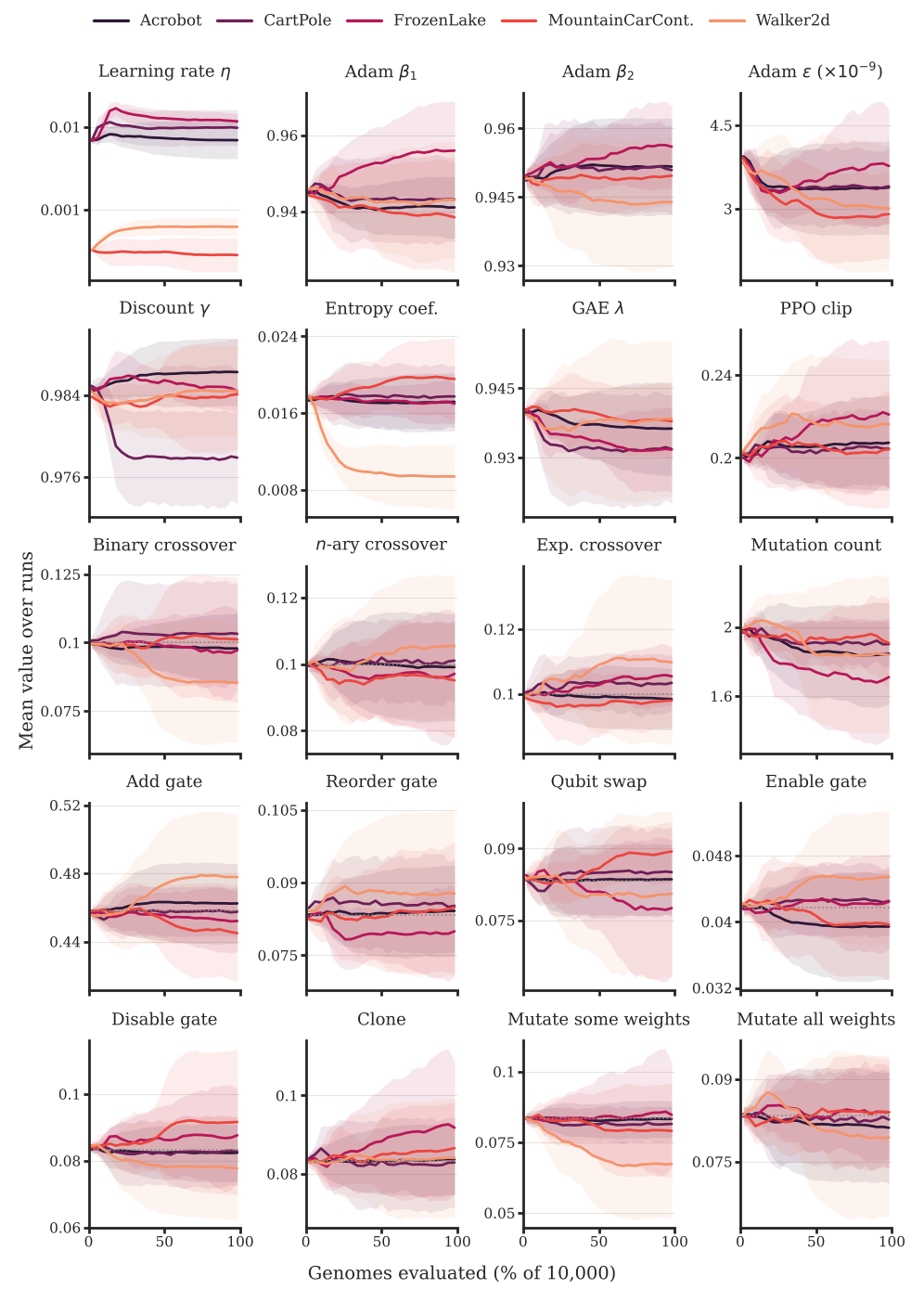}
    \caption{Evolution of the SHO-tuned settings on the RL environments (Islands + SHO). Lines show the mean value over runs as the 10,000-genome budget is used; bands show $\pm$ one standard deviation. Mutation panels show each mutation's probability of being chosen; the dotted line is EXAQC's default. Most settings stay near their starting values; Walker2d lowers its entropy coefficient and CartPole its discount factor.}
    \label{fig:sho-convergence-rl}
\end{figure}

Figures~\ref{fig:sho-convergence-uci} and~\ref{fig:sho-convergence-rl} show how the settings tuned by simplex hyperparameter optimization (SHO) evolve under the island strategy. The horizontal axis gives the fraction of the genome evaluation budget used, with 2,000 evaluations per UCI run and 10,000 per RL run. Solid lines show the mean across runs, and shaded bands show one standard deviation. Dotted lines in the mutation panels mark EXAQC's default selection probabilities.

\paragraph{UCI classification.}
The learning rate shows the clearest dataset-specific adjustment across the 10 runs per task. The mean rises early and levels off near $2.3\times10^{-2}$ for Iris, $2.1\times10^{-2}$ for Seeds, and $1.7\times10^{-2}$ for Wine. Breast Cancer follows the opposite trajectory, with its mean declining to approximately $5.3\times10^{-3}$. Most of this separation emerges within the first quarter of the budget. The Adam coefficients and evolutionary operator settings shift less consistently across tasks. For example, the mean mutation count rises slightly above two for Iris and falls below two for Seeds, while the mutation selection probabilities remain close to their defaults. Many of these settings show substantial run-to-run variation even after their means stabilize.

\paragraph{Reinforcement learning.}
The RL runs also show environment-specific learning-rate trajectories. Acrobot, CartPole, and FrozenLake finish with mean learning rates on the order of $10^{-2}$, while MountainCarContinuous and Walker2d finish below $10^{-3}$. Among the PPO settings, Walker2d shows the clearest reduction in the entropy coefficient, from roughly $0.017$ to $0.009$, and CartPole lowers its discount factor from about $0.985$ to $0.978$. Both shifts occur mainly in the first half of the budget. Changes in the evolutionary operators are smaller relative to their run-to-run spread, although Walker2d increases the probability of adding a gate and decreases the probability of mutating a subset of circuit weights.

Across both benchmarks, the clearest changes in the mean occur in training settings, while most evolutionary operator settings show smaller aggregate shifts. These trajectories describe how SHO allocates its search across settings. A stable mean can coexist with substantial variation across runs, and the plots alone cannot establish the performance effect of changing any individual setting.

\subsection{Evolved circuits}

\begin{figure}[!h]
    \centering
    \includegraphics[width=0.5\linewidth]{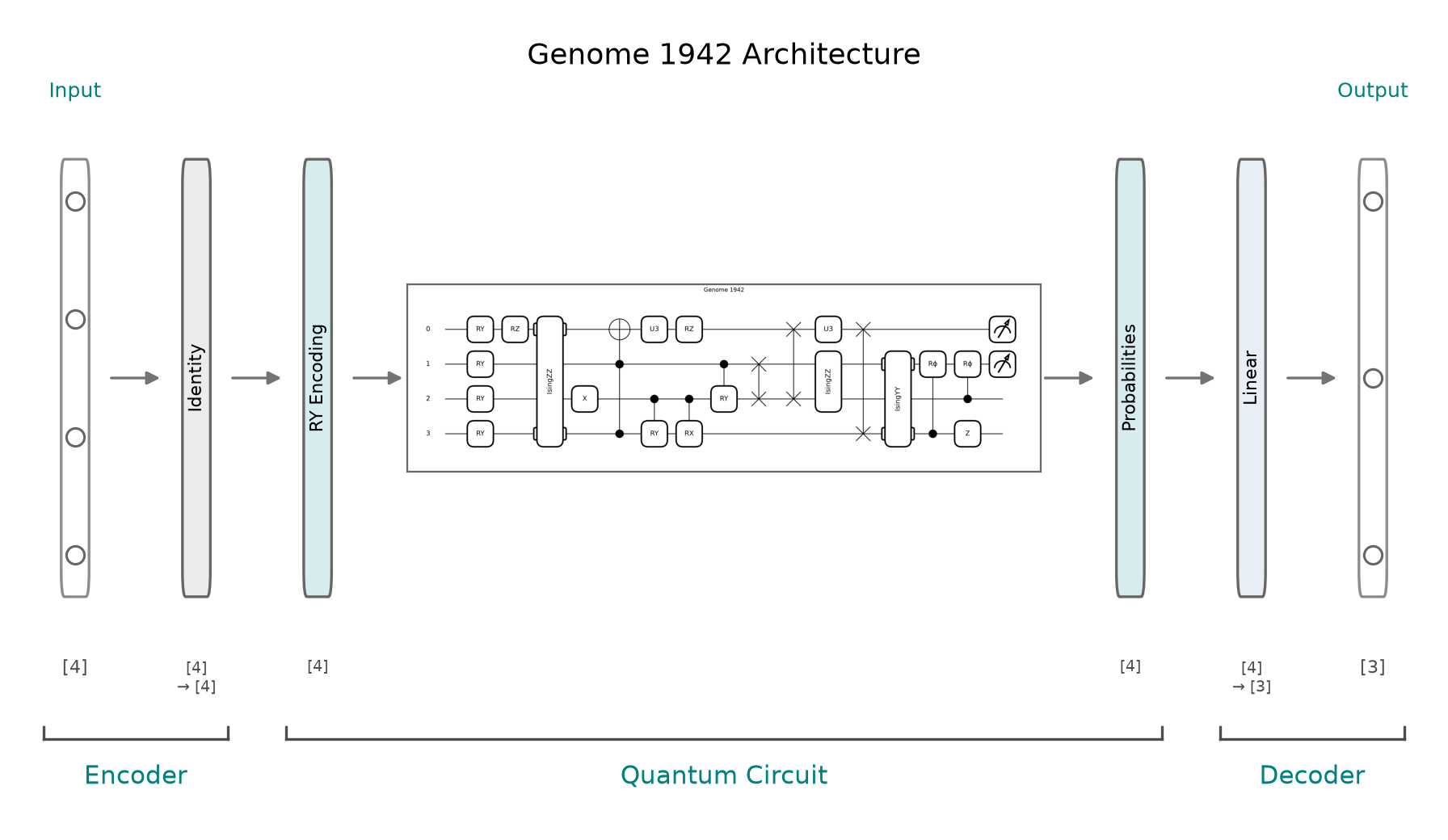}
    \caption{Best genome for Iris}
    \label{fig:genome-iris}
\end{figure}

\begin{figure}[!h]
    \centering
    \includegraphics[width=0.5\linewidth]{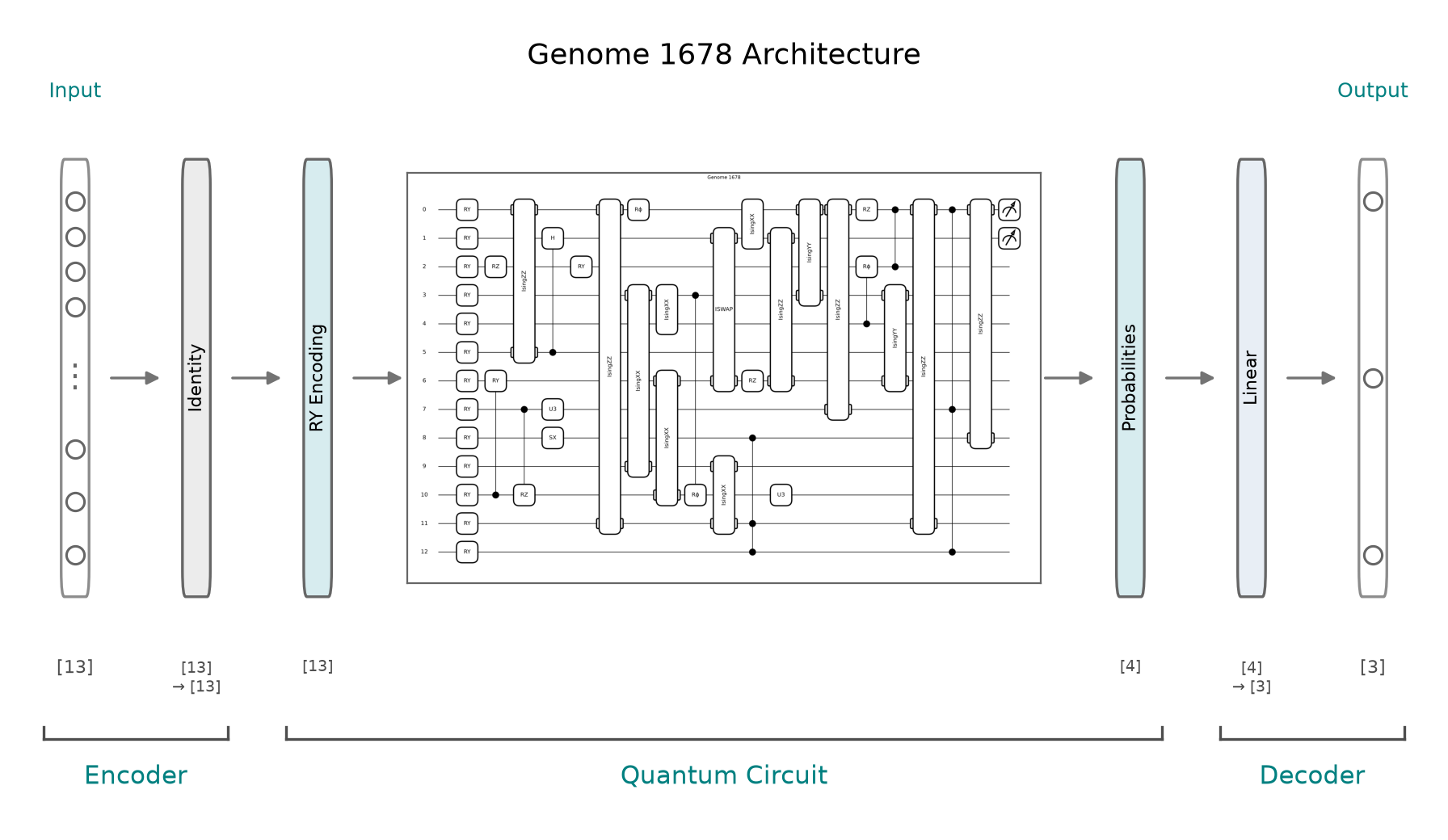}
    \caption{Best genome for Wine}
    \label{fig:genome-wine}
\end{figure}

\begin{figure}[!h]
    \centering
    \includegraphics[width=0.5\linewidth]{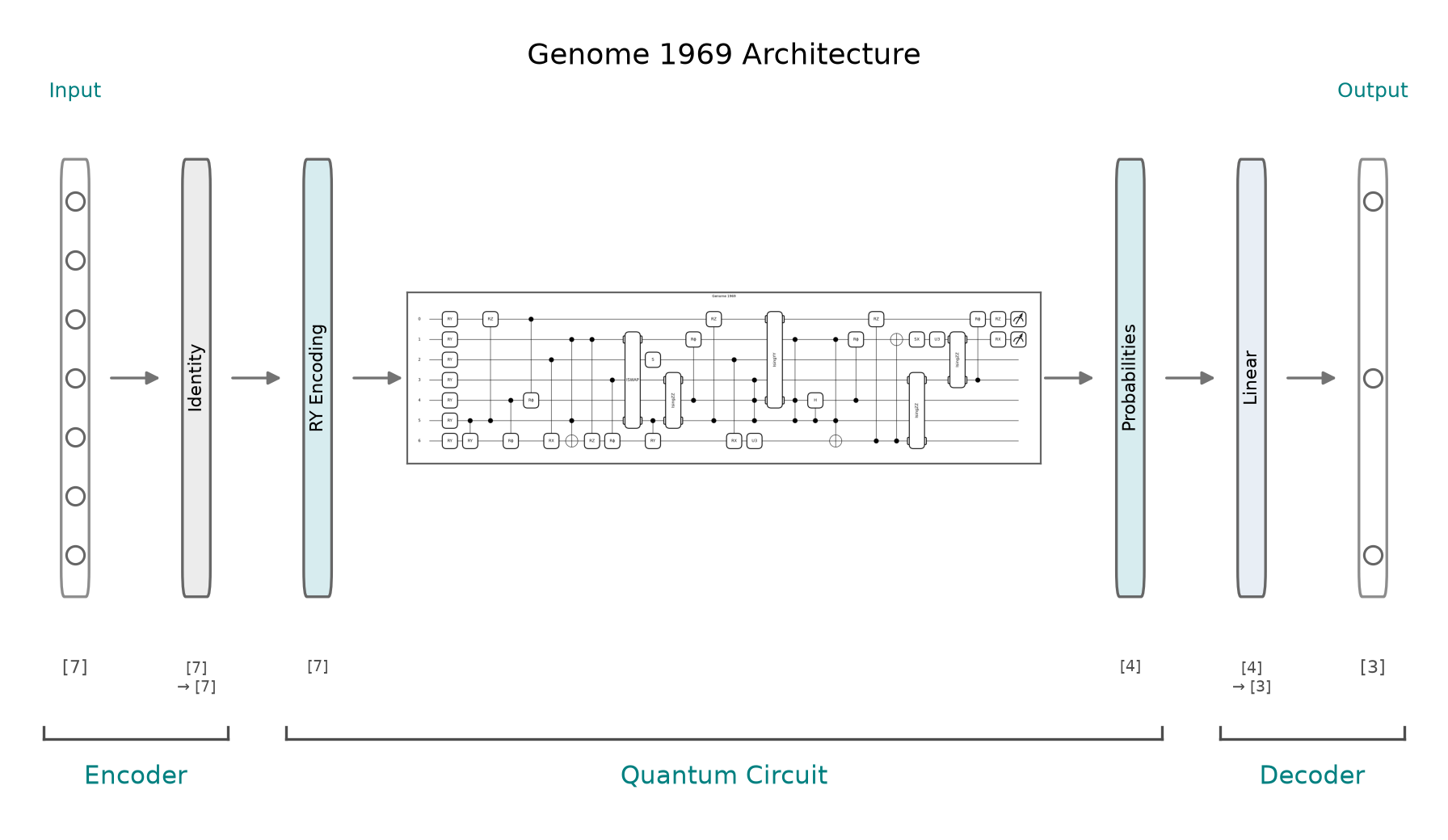}
    \caption{Best genome for Seeds}
    \label{fig:genome-seeds}
\end{figure}

\begin{figure}[!h]
    \centering
    \includegraphics[width=0.5\linewidth]{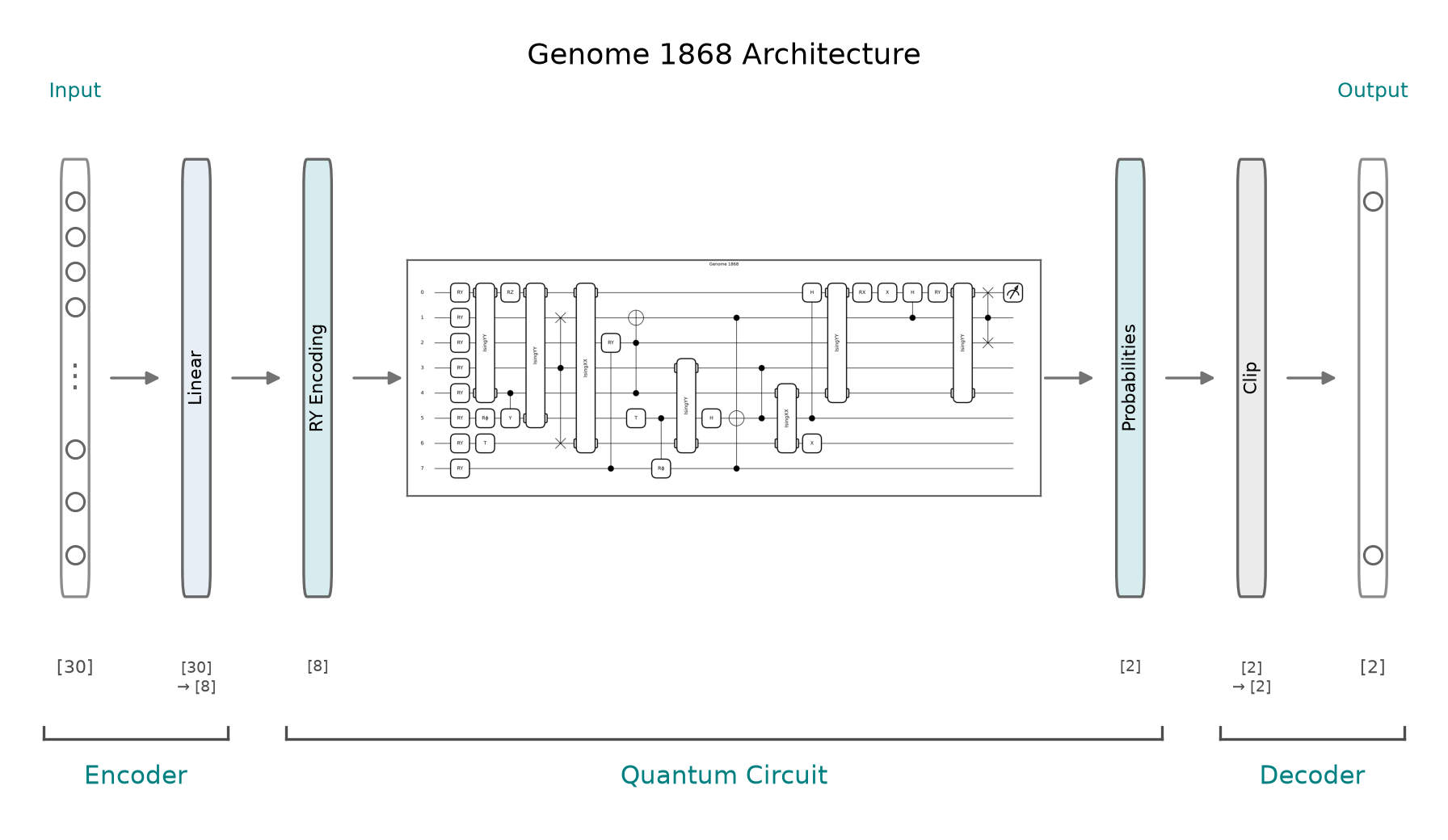}
    \caption{Best genome for Breast Cancer}
    \label{fig:genome-breast-cancer}
\end{figure}

The four genomes from fully connected island runs use $R_Y$ encoding and a probability readout. The Breast Cancer genome (Figure~\ref{fig:genome-breast-cancer}) projects 30 input features onto eight qubits with a linear encoder and uses a clipping decoder for its two outputs. The Iris (Figure~\ref{fig:genome-iris}), Seeds (Figure~\ref{fig:genome-seeds}), and Wine (Figure~\ref{fig:genome-wine}) genomes use identity encoders and map their 4, 7, and 13 features directly onto the same number of qubits, respectively. Each uses a linear decoder to map four measurement probabilities to three class scores. All four circuits combine single-qubit gates with controlled and Ising interactions.

\end{document}